\documentclass[10pt,twocolumn,letterpaper]{article}
\usepackage{cvpr}
\usepackage{colortbl,multirow,tabularx,needspace,stfloats,flushend}
\usepackage{xspace,mathtools,placeins}
\definecolor{tableours}{RGB}{238,240,242}
\newsavebox{\resulttablebox}
\newcommand{\method}{BiSeek\xspace}
\newcommand{\jf}{\mathcal{J}\&\mathcal{F}}
\newcommand{\jscore}{\mathcal{J}}
\newcommand{\fscore}{\mathcal{F}}
\DeclareMathOperator*{\argmin}{arg\,min}
\newcommand{\R}{\mathbb{R}}
\definecolor{bestblue}{RGB}{67,56,202}
\definecolor{secondorange}{RGB}{245,154,53}
\definecolor{bestbg}{RGB}{239,239,255}
\definecolor{secondbg}{RGB}{255,244,230}
\newcommand{\bestnum}[1]{\textcolor{bestblue}{\textbf{#1}}}
\newcommand{\secondnum}[1]{\textcolor{secondorange}{\textbf{#1}}}
\newcommand{\bestcell}[1]{\cellcolor{bestbg}\bestnum{#1}}
\newcommand{\secondcell}[1]{\cellcolor{secondbg}\secondnum{#1}}
\definecolor{PreprintBlue}{HTML}{1468AA}
\usepackage[breaklinks,colorlinks,allcolors=PreprintBlue]{hyperref}
\newcommand{\PreprintAuthor}[2]{\mbox{#1\textsuperscript{#2}}}
\newcommand{\PreprintAuthorSep}{\hspace{.65em}\allowbreak}
\newcommand{\PreprintAffiliation}[2]{\mbox{\textsuperscript{#1}#2}}
\newcommand{\PreprintAffiliationSep}{\hspace{.95em}\allowbreak}
\newcommand{\PreprintAuthors}{%
  \PreprintAuthor{Deshui Miao}{1}\PreprintAuthorSep
  \PreprintAuthor{Akira Gao}{2}\PreprintAuthorSep
  \PreprintAuthor{Xingsen Huang}{3}\PreprintAuthorSep
  \PreprintAuthor{Xin Li}{4,5*}\PreprintAuthorSep
  \PreprintAuthor{Haijun Zhang}{1*}\PreprintAuthorSep
  \PreprintAuthor{Ming-Hsuan Yang}{6}}
\newcommand{\PreprintPDFAuthors}{Deshui Miao, Akira Gao, Xingsen Huang, Xin Li, Haijun Zhang, Ming-Hsuan Yang}
\newcommand{\PreprintAffiliations}{%
  \PreprintAffiliation{1}{Harbin Institute of Technology, Shenzhen}\PreprintAffiliationSep
  \PreprintAffiliation{2}{Independent Researcher}\PreprintAffiliationSep
  \PreprintAffiliation{3}{Hainan University}\par
  \PreprintAffiliation{4}{Pengcheng Laboratory}\PreprintAffiliationSep
  \PreprintAffiliation{5}{Pazhou Lab}\PreprintAffiliationSep
  \PreprintAffiliation{6}{University of California, Merced}}
\newcommand{\PreprintAuthorNote}{\textsuperscript{*} Corresponding authors}
\hypersetup{pdftitle={BiSeek: Repurposing Generative Video--Language Models for Fine-Grained Perception},pdfauthor={\PreprintPDFAuthors},pdfdisplaydoctitle=true}
\title{\texorpdfstring{\raisebox{-3pt}[0pt][0pt]{\includegraphics[width=18pt]{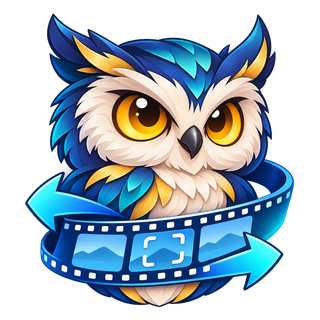}}\hspace{.2em}BiSeek: Repurposing Generative Video--Language Models for~Fine-Grained~Perception}{BiSeek: Repurposing Generative Video--Language Models for Fine-Grained Perception}}
\newcommand{\BiSeekAuthorBlock}{\begin{minipage}{.97\textwidth}
\centering
{\large\PreprintAuthors\par}
\vspace{4pt}
{\small\PreprintAffiliations\par}
\vspace{2pt}
{\footnotesize\PreprintAuthorNote\par}
\end{minipage}}
\author{\BiSeekAuthorBlock}
\makeatletter
\patchcmd{\@maketitle}{\vskip .375in}{\vskip 4pt}{}{}
\patchcmd{\@maketitle}{\vspace*{24pt}}{\vspace*{7pt}}{}{}
\patchcmd{\@maketitle}{\vspace*{12pt}}{\vspace*{2pt}}{}{}
\patchcmd{\abstract}{\vspace*{12pt}}{\vspace*{7pt}}{}{}
\patchcmd{\endabstract}{\vspace*{12pt}}{\vspace*{6pt}}{}{}
\apptocmd{\@maketitle}{\noindent\begin{minipage}{\textwidth}
  \centering\captionsetup{hypcap=false}
  \includegraphics[width=\textwidth]{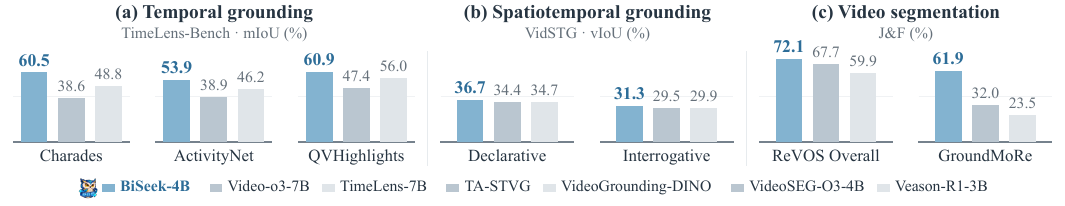}
  \captionof{figure}{\textbf{Fine-grained perception across three tasks.}
  \method-4B (blue) is compared with representative methods (gray) on
  (a) temporal grounding with TimeLens-Bench mIoU,
  (b) spatiotemporal grounding with video IoU on VidSTG declarative and interrogative queries,
  and (c) video segmentation with $\jf$ on ReVOS Overall and GroundMoRe.
  Bar heights and labels show the original percentages.}
  \label{fig:task_radar}
\end{minipage}\par\vspace{5pt}}{}{}
\makeatother
\begin{document}
\maketitle
\raggedbottom
\begin{abstract}
Fine-grained video perception requires language understanding to be associated with specific times and regions. Generative video--language models provide semantic context through autoregressive response states, while their native video positions retain temporal and spatial indices. Under a video-first input order, however, causal attention prevents these visual positions from incorporating the subsequent instruction. We introduce \method, which brings language conditioning into native video states through the joint design of bidirectional contextualization and structure-preserving readouts. The encoder allows video and query positions to integrate the complete input before prediction. The readouts use unit boundaries for temporal extent, time-addressed spatial patches for box geometry, and query--boundary conditions for mask-set prediction with independently encoded image features. All output times reuse one backbone encoding of the video--query pair, without an intermediate generated response. \method achieves strong results on Charades-TimeLens and leads the listed comparisons on ReVOS and GroundMoRe.
\end{abstract}
\par\noindent{\small\urlstyle{same}\textbf{Project page}\enspace\href{https://yahooo-m.github.io/BiSeek/}{\nolinkurl{https://yahooo-m.github.io/BiSeek/}}\par}

\section{Introduction}
\label{sec:intro}

\begin{figure*}[!tbp]
  \centering
  \includegraphics[width=\textwidth]{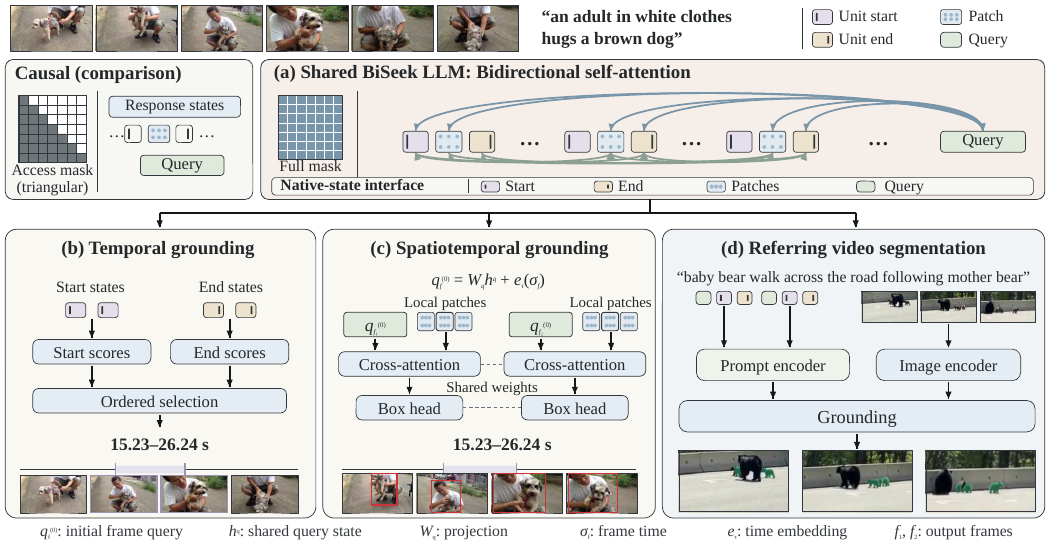}
  \caption{\textbf{Overview of \method.}
  (a) Bidirectional video--query encoding supports
  (b) interval localization, (c) box-tube prediction, and (d) SAM~3 grounding and set decoding.
  BiSeek-2B examples: VidSTG (b,c) and MeViS (d).}
  \label{fig:overall}
\end{figure*}

Language-guided video perception links referring instructions to temporal intervals, box trajectories, and pixel masks. For ``an adult in white clothes hugs a brown dog,'' these tasks locate the interaction, follow the person, and delineate the target. The query determines which visual evidence matters.

Generative video--language models connect semantic understanding to structured predictions through causal response generation. For temporal grounding, Time-R1 generates reasoning followed by event timestamps~\cite{wang2025timer1}, and TimeLens outputs start and end timestamps as text~\cite{zhang2026timelens}. For spatiotemporal grounding, STVG-R1 generates a target ID and time range to select a precomputed spatial track~\cite{Zhang2026STVGR1}, while STVG-o1 autoregressively generates intermediate box reasoning before a final temporally aligned box sequence~\cite{Gu2025STVGo1}. For segmentation, VideoLISA uses response-token states~\cite{bai2024videolisa}, and SetCon conditions mask sets on generated concept states~\cite{zhang2026setcon}. These methods route task predictions through generated responses.

Under video-first causal attention, native video positions cannot incorporate the subsequent instruction. Temporal queries such as ``picking up a cup'' and ``handing it over'' specify different intervals. Referring to ``the giver'' or ``the receiver'' selects different box trajectories, while ``the receiver'' and ``both people'' require different mask sets. Yet for a fixed sampled visual input, these query changes leave the native boundary and patch states unchanged. Response states integrate video and instruction, but index generated content rather than native times and patches. We therefore seek to contextualize native positions with the query before predicting each output.

We propose \method, a bidirectional video--query encoder for fine-grained perception (Figure~\ref{fig:overall}). Every valid video and query position can incorporate the complete input, bringing referring semantics and full-clip context to native temporal boundaries and spatial patches. These contextualized states retain their indices and serve as the shared interface for the three tasks.

Structure-preserving readouts recover the queried event from unit boundaries, the referred object's trajectory from time-addressed patches, and its masks from query--boundary conditions with independently encoded image features. All output times reuse one video--query encoding, without an intermediate generated response.

Experiments cover temporal grounding, spatiotemporal grounding, and referring video segmentation at 2B and 4B scales. \method-4B reaches $60.5$ mean temporal IoU on Charades-TimeLens, $36.7/31.3$ mean video IoU on VidSTG declarative/interrogative queries, and $72.1/61.9$ $\jf$ on ReVOS/GroundMoRe. Controlled ablations examine encoding, readouts, and joint training. Figure~\ref{fig:task_radar} summarizes the comparisons.

Our main contributions are as follows:
\begin{itemize}
    \item We propose \method, a bidirectional video--query encoder that contextualizes native temporal and spatial states with the complete referring instruction.
    \item We introduce structure-preserving readouts that recover intervals, box tubes, and mask sets from unit boundaries, time-addressed patches, and query--boundary conditions.
    \item Extensive experiments and ablations across three tasks validate \method, with strong results on Charades-TimeLens and leading scores among the listed methods on ReVOS and GroundMoRe.
\end{itemize}

\section{Related Work}
\label{sec:related}

\subsection{Generative models for perception}

A common interface between MLLMs and dense prediction is to use language-model states as semantic conditions for visual decoders. For images, LISA introduces a generated segmentation token~\cite{lai2024lisa}, while PixelLM extends this interface to multiple targets through a segmentation codebook and lightweight pixel decoder~\cite{ren2024pixellm}. Video methods further organize these conditions across frames: VideoLISA learns a shared tracking-token state with multi-frame supervision~\cite{bai2024videolisa}, and Sa2VA connects language-model states to SAM~2 for image and video segmentation~\cite{yuan2025sa2va}. Object-level representations provide another way to maintain semantic conditions over time. UniPixel combines dedicated tokens with an object memory bank~\cite{liu2025unipixel}; SetCon generates clip-level concept states through a causal LVLM and uses them to condition SAM~3 set prediction across frames~\cite{zhang2026setcon}.

Alongside these semantic interfaces, explicit reasoning guides evidence collection and alignment. VideoSEG-O3 gathers keyframe evidence through multi-turn temporal-spatial reasoning~\cite{dai2026videosego3}, while Veason-R1 uses reasoning supervision and rewards for temporal and spatial alignment~\cite{gong2025veasonpreprint}. These approaches motivate the use of generative models' semantic capabilities for fine-grained perception. \method instead develops query-conditioned representations at native video positions, from which prediction heads directly recover temporal and spatial structure.

\subsection{Bidirectional representation learning}

Adapting a generative model for representation learning also changes the context available to its hidden states. LLM2Vec combines bidirectional attention with representation-oriented training~\cite{behnamghader2024llm2vec}, and NV-Embed removes the causal mask during contrastive training and introduces latent-attention pooling for text embeddings~\cite{lee2025nvembed}. Both adapt decoder models to encode context for representation tasks.

For visual representations, Wu et al.~\cite{wu2026dropoff} use linear probes and attention interventions to trace segmentation quality through the vision encoder, adapter, and LLM. Their bidirectional attention among image tokens alleviates limited context at early patch positions, while other token pairs retain causal masking. For a video followed by a referring query, causal attention also prevents native visual states from incorporating the query. \method jointly contextualizes video and query positions, bringing the referring instruction into temporal boundaries and spatial patches before prediction.

\subsection{Structured decoding for video grounding}

Video grounding connects language to several output structures through different decoding mechanisms. For temporal intervals, Time-R1 and TimeLens develop training recipes for language-based timestamp prediction~\cite{wang2025timer1,zhang2026timelens}. For spatio-temporal tubes, TubeDETR couples temporal queries with time-aligned cross-attention~\cite{Yang2022TubeDETR}, while CG-STVG refines localization by extracting and filtering visual context~\cite{Gu2024CGSTVG}.

For video masks, MTTR decodes learned object queries against multimodal features~\cite{botach2022mttr}, and ReferFormer initializes its queries from language features~\cite{wu2022referformer}. Promptable segmentation models offer complementary decoding capabilities: SAM~2 supports segmentation and propagation~\cite{ravi2025sam2}, while SAM~3 supports concept-conditioned object-set prediction~\cite{carion2026sam3}. \method connects interval, tube, and mask-set prediction to a common query-conditioned encoding.

\section{Method}
\label{sec:method}

\subsection{Perception at native video positions}
\label{sec:problem}

Given a video $\mathcal V$ and a referring instruction $q$, \method predicts a task-specific interval, single-target box tube, or mask set from their joint encoding. We study offline perception, with the sampled video and complete instruction available at prediction time.

As shown in Figure~\ref{fig:overall}, the Qwen3-VL encoder~\cite{bai2025qwen3vl} jointly contextualizes native video and query positions. The selected readout uses unit boundaries for temporal extent, spatial patches for box geometry, or query--boundary conditions for mask-set prediction.

\subsection{Bidirectional video--query contextualization}
\label{sec:encoding}

The processor groups sampled frames into $T$ temporal units, each containing a spatial visual-token block between vision-start and vision-end positions. Omitting chat delimiters, the input sequence is
\begin{equation}
 X=[\tau_1,s_1,V_1,e_1,\ldots,\tau_T,s_T,V_T,e_T,Q],
 \label{eq:sequence}
\end{equation}
where $\tau_t$ denotes the native timestamp representation of unit $t$, $V_t$ is its spatial token block, and $s_t,e_t$ are its existing vision delimiters. In readout formulas, $\tau_t$ denotes the corresponding clip-relative time in seconds. $Q$ contains the complete query-bearing instruction. Each native unit groups two sampled context frames.

Causal attention makes the information available at these positions depend on their sequence order. With $Q$ after the video, boundary and patch states cannot incorporate the instruction. We instead allow every valid input position to attend to every other valid position. For attention scores $S$, the attention matrix is
\begin{equation}
 \begin{gathered}
 A=\operatorname{softmax}(S+M),\\
 M_{ij}=0\ \text{for valid }j,\qquad
 M_{ij}=-\infty\ \text{for padding }j.
 \end{gathered}
 \label{eq:attention}
\end{equation}

Native positional encoding, visual processing, and padding masks are retained. The encoder $E_\theta$, with parameters $\theta$, maps the $L$-token input to normalized states of hidden width $d$:
\begin{equation}
 H=E_\theta(X)\in\R^{L\times d}.
 \label{eq:encode}
\end{equation}

We retain each unit's $N_p$ post-merge patch states $P_t\in\R^{N_p\times d}$ and gather its native boundary states. We read the query state immediately before the closing delimiter of the user turn. For sequence indices $p_t^s,p_t^e,p^q$,
\begin{equation}
 h_t^s=H_{p_t^s},\qquad h_t^e=H_{p_t^e},\qquad h^q=H_{p^q}.
 \label{eq:states}
\end{equation}

\subsection{Structure-preserving readouts}
\label{sec:structured-readouts}

\paragraph{Temporal extent.}
\label{sec:temporal}
Two trainable output-only rows of the language-model head, $w_s,w_e\in\R^d$, map the start and end boundary states $h_t^s$ and $h_t^e$ to endpoint logits. They are initialized from the language-head rows for start and end. The instruction influences these linear scores through the contextualized boundary states. With temperature $\vartheta$,
\begin{equation}
 \begin{aligned}
 \ell_t^s&=w_s^\top h_t^s,&p_s(t)&=\operatorname{softmax}_t(\ell^s/\vartheta),\\
 \ell_t^e&=w_e^\top h_t^e,&p_e(t)&=\operatorname{softmax}_t(\ell^e/\vartheta).
 \end{aligned}
 \label{eq:temporal-readout}
\end{equation}

The two distributions are normalized independently over valid units. Order-constrained decoding selects a valid endpoint pair,
\begin{equation}
 (\hat i,\hat j)=\operatorname*{arg\,max}_{1\leq i\leq j\leq T}
 (\ell_i^s+\ell_j^e),
 \label{eq:ordered-decode}
\end{equation}
For distinct units, we use their timestamps as endpoints. For a single unit, we use its temporal cell. Cell boundaries lie midway between adjacent distinct timestamps, with outer edges at zero and clip duration. VTG and STVG share this readout.

\paragraph{Time-addressed box geometry.}
\label{sec:tube}
The box readout aligns each requested output frame $f$ at time $\sigma_f$ with the encoded temporal units and uses the shared query state to specify the referent. Let $u(f)=\argmin_t|\sigma_f-\tau_t|$. The spatial memory includes every patch from the nearest temporal unit and each valid adjacent unit,
\begin{equation}
 \mathcal N_f=\{u(f)-1,u(f),u(f)+1\}\cap\{1,\ldots,T\}.
 \label{eq:local-window}
\end{equation}
The initial frame query $q_f^{(0)}$ uses a learned projection $W_q$ and time encoding $e_\tau$:
\begin{equation}
 q_f^{(0)}=W_qh^q+e_\tau(\sigma_f).
 \label{eq:frame-query}
\end{equation}

For patch $m$ in unit $t\in\mathcal N_f$, the learned projection $W_p$ is combined with spatial, absolute-time, and relative-time encodings $e_{xy},e_\tau,e_\Delta$:
\begin{equation}
 \begin{aligned}
 z_{t,m}^{(f)}={}&W_pP_{t,m}+e_{xy}(x_m,y_m)\\
 &+e_\tau(\tau_t)+e_\Delta(\sigma_f-\tau_t).
 \end{aligned}
 \label{eq:patch-memory}
\end{equation}
Patch centers $(x_m,y_m)\in[0,1]^2$ lie on the post-merge grid; absolute timestamps and relative offsets are normalized by clip duration. The spatial memory $\mathcal Z_f$ supplies cross-attention keys and values, followed by residual feed-forward~updates,
\begin{equation}
 q_f^{(k+1)}=\operatorname{Block}_k(q_f^{(k)},\mathcal Z_f),
 \qquad k=0,1.
 \label{eq:tube-attention}
\end{equation}

A box head maps $q_f^{(2)}$ to normalized corner coordinates. All requested-time queries read the same backbone encoding and can be decoded in parallel. Their local memories retain access to full-video semantic context through the already contextualized patch states. At inference, the temporal readout proposes intervals. We rerank interval--tube pairs by temporal confidence, box continuity, and coverage.

\paragraph{Temporally indexed mask conditioning.}
\label{sec:readout}
Dense mask prediction combines semantic context from the video with spatial evidence from the current image. We form a condition for each native temporal unit by combining the shared query state with its two boundary states,
\begin{equation}
 \begin{aligned}
 R_t&=[h^q;h_t^s;h_t^e]\in\R^{3\times d},\\
 C_t&=\phi(R_t)\in\R^{3\times256}.
 \end{aligned}
 \label{eq:readout}
\end{equation}
The shared two-layer MLP $\phi$, with ReLU activation, projects each row independently. It preserves three conditions per unit: shared referring context and two unit-specific states. SAM~3's prediction slots represent individual objects, allowing the condition length to stay fixed as the referred target count changes~\cite{carion2026sam3}.

\label{sec:alignment}
During training, grounding frames in the sampled context retain their native unit assignments. For remaining training frames and all dense inference frames $I_f$ at time $\sigma_f$, we select the nearest unit, breaking ties in favor of the earlier unit.
\begin{equation}
 u(f)=\argmin_t|\sigma_f-\tau_t|,\qquad
 \widetilde C_f=C_{u(f)}.
 \label{eq:alignment}
\end{equation}
The frame is independently encoded to supply its spatial evidence. The matched condition enters the SAM~3 grounding encoder alongside these image features, followed by set decoding:
\begin{equation}
 \begin{aligned}
 Z_f&=E_{\mathrm{img}}(I_f),\\
 \widehat{\mathcal S}_f&=D_{\mathrm{set}}\bigl(G(Z_f,\widetilde C_f)\bigr).
 \end{aligned}
 \label{eq:segmentation}
\end{equation}

The projected conditions supply the grounding encoder's language features. The set decoder predicts candidate masks, boxes, and confidence scores, which are filtered into the output target set. Video association and propagation connect predictions across frames while reusing the encoded semantic conditions.

\subsection{Learning for structured perception}
\label{sec:training}

Training alternates task-homogeneous updates. Temporal examples supervise endpoint classification, interval overlap, and ordering. The continuous interval losses use soft endpoints $\bar b_s=\sum_t p_s(t)\tau_t$ and $\bar b_e=\sum_t p_e(t)\tau_t$, allowing gradients to reach both endpoint distributions. Each endpoint classification loss has unit weight. The overlap loss $1-\mathrm{tIoU}$ and the ordering penalty $\max(0,\bar b_s-\bar b_e)$ each have weight 5. Tube examples add L1 and generalized-IoU losses with relative weights $5:2$ on annotated frames. Video and image segmentation examples use the SAM~3 set objective, with visible referred instances as the target set.

LoRA adapts the language backbone~\cite{hu2022lora} together with the temporal output rows, tube readout, and condition projection. Mask supervision also trains the SAM~3 grounding transformer and prediction heads. The base language weights and the Qwen and SAM~3 visual backbones remain frozen. Each task updates the shared language adapters and its active output branch.

\section{Experiments}
\label{sec:experiments}

\subsection{Experimental setup}
\label{sec:setup}

\paragraph{Implementation details.}
The default 2B and 4B models share the same task mixture and optimization schedule. We initialize the language and mask branches from Qwen3-VL-Instruct~\cite{bai2025qwen3vl} and SAM~3~\cite{carion2026sam3}. We train for 30,210 updates on eight GPUs with global batch size 32 and bfloat16 precision. AdamW uses a peak learning rate of $4\times10^{-5}$, weight decay $0.05$, and 906 warmup updates followed by cosine decay. LoRA~\cite{hu2022lora} uses rank 64, scale 128, and dropout $0.05$. The learning-rate multipliers are $2.5$ for temporal and tube parameters and $0.25$ for SAM~3 grounding.

We sample RVOS, image segmentation, VTG, and STVG updates in a $30{:}10{:}30{:}30$ ratio. RVOS uses MeViS, Ref-DAVIS17, Ref-YouTube-VOS, and ReVOS. Image supervision comes from MUSE, RefCOCO/+/g, gRefCOCO, and ReasonSeg. We use TimeLens-100K for VTG and processed VidSTG and HC-STVG training queries for STVG.

We sample complete clips at 2~FPS for localization. RVOS training uses up to 32 context frames and up to eight grounding frames. At inference we uniformly sample up to 32 context frames for MeViS, ReVOS, and ReasonVOS. The tube decoder has width 256 and two eight-head cross-attention layers. We compute endpoint probabilities at temperature $0.05$ and decode ordered pairs. For VTG we round predicted endpoints to the nearest second, breaking ties to even. For STVG we rerank five candidate intervals using temporal confidence, tube continuity (weight $0.25$), and coverage (weight $0.1$).

\paragraph{Datasets and metrics.}
RVOS is evaluated on MeViS \texttt{valid}~\cite{ding2023mevis}, ReVOS~\cite{yan2024visa}, GroundMoRe test~\cite{deng2025groundmore}, and ReasonVOS~\cite{bai2024videolisa}, using region similarity $\jscore$, contour accuracy $\fscore$, and their mean $\jf$. MeViS and ReVOS evaluate the union of referred instances per expression. ReVOS Overall averages the Referring and Reasoning group means equally. VTG uses Charades-TimeLens, ActivityNet-TimeLens, and QVHighlights-TimeLens~\cite{zhang2026timelens}, reporting mean temporal IoU and Recall@1 at IoU thresholds $0.3/0.5/0.7$. STVG uses VidSTG test~\cite{Zhang2020STGRN}, HC-STVG v1 test, and HC-STVG v2 validation~\cite{Tang2022STGVT}, reporting mean temporal and video IoU. VidSTG results separate declarative and interrogative queries.

\subsection{Video segmentation}
\label{sec:results}

On MeViS \texttt{valid} (Table~\ref{tab:main}), \method-4B scores $65.3$ $\jf$, $2.4$ points above VIRST-7B~\cite{hong2026virst}. On ReVOS Overall it scores $72.1$, $2.6$ points above SetCon-8B~\cite{zhang2026setcon}. At the 2B scale, \method exceeds VideoSEG-O3~\cite{dai2026videosego3} by $6.5/4.8$ points on MeViS/ReVOS.

On GroundMoRe~\cite{deng2025groundmore}, \method-4B processes clips at 6~FPS, returning empty masks outside the predicted interval. We score 20 uniformly sampled frames for each of 2,005 test queries. The overall $\jf$ scores for \method-4B and VideoSEG-O3-4B~\cite{dai2026videosego3} are $61.9/32.0$, with $62.3/34.7$ on causal questions and $56.5/37.4$ on descriptive questions. On ReasonVOS, \method-4B scores $72.2$ compared with $68.0$ for SetCon-8B~\cite{zhang2026setcon}.

Wen et al.~\cite{wen2026tcovp} also report $\jf$ scores of $65.2$ on MeViS and $55.4$ on GroundMoRe for TCoVP-M-4B, and $72.1$ on ReasonVOS for TCoVP-4B.

\begin{table*}[!tbp]
\centering
\caption{Video segmentation (\%). Blue and orange mark the two highest scores per column. Green gives the point difference between \method-4B and the best external result in this table. ReasonVOS query sets vary by method (458 queries for \method and 253 long queries for Veason-R1).}
\label{tab:main}
\scriptsize
\renewcommand{\arraystretch}{0.95}
\setlength{\aboverulesep}{1pt}
\setlength{\belowrulesep}{1pt}
\setlength{\tabcolsep}{1.5pt}
\definecolor{tablegain}{RGB}{41,113,85}
\newcommand{\gaincell}[2]{\begin{tabular}[c]{@{}c@{}}\bestnum{#1}\\[-1pt]{\scriptsize\color{tablegain}$+#2$}\end{tabular}}
\def\resulttablecontent{
\toprule
\multirow{3}{*}{\textbf{Method}} & \multirow{3}{*}{\textbf{Venue/Year}} & \multicolumn{3}{c|}{\multirow{2}{*}{\textbf{MeViS \texttt{valid}}}} & \multicolumn{3}{c|}{\multirow{2}{*}{\textbf{GroundMoRe}}} & \multicolumn{9}{c|}{\textbf{ReVOS}} & \multirow{2}{*}{\textbf{ReasonVOS}}\\
\cmidrule(lr){9-17}
 &  &  &  &  &  &  &  & \multicolumn{3}{c|}{\textbf{Referring}} & \multicolumn{3}{c|}{\textbf{Reasoning}} & \multicolumn{3}{c|}{\textbf{Overall}} & \\
\cmidrule(lr){3-5}\cmidrule(lr){6-8}\cmidrule(lr){9-11}\cmidrule(lr){12-14}\cmidrule(lr){15-17}\cmidrule(lr){18-18}
 & & $\boldsymbol{\jf}$ & $\boldsymbol{\jscore}$ & $\boldsymbol{\fscore}$ & $\boldsymbol{\jf}$ & $\boldsymbol{\jscore}$ & $\boldsymbol{\fscore}$ & $\boldsymbol{\jf}$ & $\boldsymbol{\jscore}$ & $\boldsymbol{\fscore}$ & $\boldsymbol{\jf}$ & $\boldsymbol{\jscore}$ & $\boldsymbol{\fscore}$ & $\boldsymbol{\jf}$ & $\boldsymbol{\jscore}$ & $\boldsymbol{\fscore}$ & $\boldsymbol{\jf}$\\
\midrule
LMPM (Swin-T)~\cite{ding2023mevis} & ICCV 2023 & 37.2 & 34.3 & 40.2 & -- & -- & -- & -- & -- & -- & -- & -- & -- & -- & -- & -- & --\\
VideoLISA-3.8B~\cite{bai2024videolisa} & NeurIPS 2024 & 44.4 & 41.3 & 47.6 & -- & -- & -- & -- & -- & -- & -- & -- & -- & -- & -- & -- & 47.5\\
GLUS-7B~\cite{lin2025glus} & CVPR 2025 & 51.3 & 48.5 & 54.2 & -- & -- & -- & 58.3 & 56.0 & 60.7 & 51.4 & 48.8 & 53.9 & 54.9 & -- & -- & 49.9\\
VRS-HQ-7B~\cite{gong2025vrshq} & CVPR 2025 & 50.6 & 47.6 & 53.7 & -- & -- & -- & 62.1 & 59.8 & 64.5 & 56.1 & 53.5 & 58.7 & 59.1 & 56.6 & 61.6 & --\\
UniPixel-7B~\cite{liu2025unipixel} & NeurIPS 2025 & 55.8 & 53.2 & 58.3 & -- & -- & -- & 65.8 & 63.9 & 67.8 & 61.5 & 59.4 & 63.7 & 63.7 & 61.7 & 65.7 & --\\
Veason-R1-3B~\cite{gong2025veasonpreprint,wen2026tcovp} & CVPR 2026 & -- & -- & -- & 23.5 & 22.0 & 25.0 & 63.0 & 60.3 & 65.6 & 56.8 & 53.6 & 60.0 & 59.9 & 56.9 & 62.8 & 55.2\\
Veason-R1-7B~\cite{gong2025veasonpreprint} & CVPR 2026 & -- & -- & -- & -- & -- & -- & 63.6 & 60.7 & 66.5 & 59.0 & 55.8 & 62.2 & 61.3 & 58.2 & 64.4 & 59.9\\
VIRST-7B~\cite{hong2026virst} & CVPR 2026 & \secondnum{62.9} & \secondnum{60.4} & 65.4 & -- & -- & -- & 70.8 & \secondnum{68.8} & 72.8 & 66.1 & 63.9 & 68.3 & 68.4 & \secondnum{66.3} & 70.6 & --\\
VideoSEG-O3-2B~\cite{dai2026videosego3} & ICML 2026 & 55.6 & 52.5 & 58.6 & 29.1 & 27.4 & 30.7 & 67.5 & 65.0 & 70.0 & 62.0 & 59.0 & 65.0 & 64.8 & 62.0 & 67.5 & 60.2\\
VideoSEG-O3-4B~\cite{dai2026videosego3} & ICML 2026 & 60.0 & 57.0 & 63.0 & 32.0 & 30.2 & 33.7 & 70.3 & 67.7 & 72.9 & 65.1 & 62.4 & 67.9 & 67.7 & 65.0 & 70.4 & 62.9\\
SetCon-8B~\cite{zhang2026setcon} & NeurIPS 2026 & 62.4 & -- & -- & -- & -- & -- & -- & -- & -- & -- & -- & -- & 69.5 & -- & -- & 68.0\\
\midrule
\rowcolor{tableours}
\textbf{\method-2B} & -- & 62.1 & 58.0 & \secondnum{66.3} & \secondnum{58.0} & \secondnum{57.9} & \secondnum{58.1} & \secondnum{71.2} & 67.8 & \secondnum{74.6} & \secondnum{68.0} & \secondnum{64.6} & \secondnum{71.4} & \secondnum{69.6} & 66.2 & \secondnum{73.0} & \secondnum{68.5}\\
\rowcolor{tableours}
\textbf{\method-4B} & -- & \gaincell{65.3}{2.4}& \gaincell{61.7}{1.3}& \gaincell{68.8}{3.4}& \gaincell{61.9}{29.9}& \gaincell{61.1}{30.9}& \gaincell{62.7}{29.0}& \gaincell{74.0}{3.2}& \gaincell{70.9}{2.1}& \gaincell{77.1}{4.2}& \gaincell{70.2}{4.1}& \gaincell{66.9}{3.0}& \gaincell{73.6}{5.3}& \gaincell{72.1}{2.6}& \gaincell{68.9}{2.6}& \gaincell{75.3}{4.7}& \gaincell{72.2}{4.2}\\
\bottomrule
}
\sbox{\resulttablebox}{\begin{tabular}{ll|ccc|ccc|ccc|ccc|ccc|c}\resulttablecontent\end{tabular}}
\setlength{\tabcolsep}{\dimexpr\tabcolsep+(\textwidth-\wd\resulttablebox)/36\relax}
\begin{tabular}{ll|ccc|ccc|ccc|ccc|ccc|c}\resulttablecontent\end{tabular}
\end{table*}

\subsection{Temporal grounding}
\label{sec:temporal-results}

Table~\ref{tab:vtg} compares interval predictions on TimeLens-Bench. \method-2B gains $15.1/11.9/7.2$ mean-IoU points over Qwen3-VL-2B~\cite{zhu2026timelens2} on Charades, ActivityNet, and QVHighlights. On Charades, \method-4B scores $60.5$ mean IoU and $40.7$ at $R_{.7}$, exceeding TimeLens-7B~\cite{zhang2026timelens} by $11.7$ and $12.3$ points. On ActivityNet and QVHighlights, it scores $53.9/60.9$ mean IoU, $6.7$ points above and $0.8$ points below Qwen3-VL-4B, respectively. TimeLens2-4B~\cite{zhu2026timelens2} reports $57.7/59.0/69.3$ mean IoU on the three benchmarks in Table~\ref{tab:vtg} order.

\begin{table*}[!tbp]
\centering
\caption{Temporal grounding on TimeLens-Bench (\%). $R_{\tau}$ denotes Recall@1 at temporal IoU threshold $\tau$. \method-4B improves mean IoU over Qwen3-VL-4B on Charades-TimeLens and ActivityNet-TimeLens.}
\label{tab:vtg}
\scriptsize
\renewcommand{\arraystretch}{0.95}
\setlength{\aboverulesep}{1pt}
\setlength{\belowrulesep}{1pt}
\setlength{\tabcolsep}{3pt}
\def\resulttablecontent{
\toprule
\multirow{2}{*}{Method} & \multirow{2}{*}{Venue/Year} & \multicolumn{4}{c}{Charades-TimeLens} & \multicolumn{4}{c}{ActivityNet-TimeLens} & \multicolumn{4}{c}{QVHighlights-TimeLens}\\
\cmidrule(lr){3-6}\cmidrule(lr){7-10}\cmidrule(lr){11-14}
& & $R_{.3}$ & $R_{.5}$ & $R_{.7}$ & mIoU & $R_{.3}$ & $R_{.5}$ & $R_{.7}$ & mIoU & $R_{.3}$ & $R_{.5}$ & $R_{.7}$ & mIoU\\
\midrule
Qwen3-VL-2B~\cite{bai2025qwen3vl,zhu2026timelens2} & arXiv 2025 & 62.7 & 44.4 & 23.4 & 43.4 & 53.7 & 41.0 & 26.5 & 39.9 & 67.8 & 53.4 & 39.3 & 52.2\\
Qwen3-VL-4B~\cite{bai2025qwen3vl,zhang2026cyclegrpo} & arXiv 2025 & 67.1 & 47.5 & 24.1 & 45.6 & 62.9 & 51.0 & 34.3 & 47.2 & \bestnum{77.6} & \bestnum{66.0} & \bestnum{50.9} & \bestnum{61.7}\\
Video-o3-7B~\cite{zeng2026videoo3,zhu2026timelens2} & ICML 2026 & 58.7 & 34.2 & 16.2 & 38.6 & 53.2 & 41.0 & 24.4 & 38.9 & 62.7 & 49.5 & 34.4 & 47.4\\
VideoChat-Flash-7B~\cite{li2025videochatflash,zhang2026timelens} & ICLR 2026 & 60.2 & 37.9 & 17.8 & 39.7 & 35.5 & 21.8 & 10.5 & 24.8 & 45.2 & 30.6 & 16.7 & 32.7\\
MiMo-VL-7B~\cite{xiaomi2025mimovl,zhang2026timelens} & arXiv 2025 & 57.9 & 42.6 & 20.5 & 39.6 & 49.3 & 38.7 & 22.4 & 35.5 & 57.1 & 42.6 & 28.4 & 41.5\\
TimeSuite-7B~\cite{zeng2025timesuite,zhu2026timelens2} & ICLR 2025 & 56.3 & 35.5 & 18.0 & 38.1 & 27.1 & 17.5 & 8.6 & 19.8 & 27.1 & 16.9 & 9.9 & 21.7\\
VideoChat-R1-7B~\cite{li2025videochatr1,zhang2026timelens} & arXiv 2025 & 51.9 & 30.8 & 11.7 & 33.7 & 35.0 & 23.9 & 11.3 & 25.0 & 29.3 & 19.1 & 9.4 & 21.5\\
Time-R1-7B~\cite{wang2025timer1,zhang2026timelens} & NeurIPS 2025 & 57.9 & 32.0 & 16.9 & 36.6 & 44.8 & 31.0 & 19.0 & 33.1 & 65.8 & 51.5 & 36.1 & 49.2\\
Qwen2.5-VL-7B~\cite{bai2025qwen25vl,zhang2026timelens} & arXiv 2025 & 59.7 & 37.8 & 16.6 & 39.3 & 44.1 & 31.0 & 16.1 & 31.4 & 41.5 & 27.8 & 15.2 & 31.6\\
TimeLens-7B~\cite{zhang2026timelens} & CVPR 2026 & 70.5 & 55.6 & 28.4 & 48.8 & 62.8 & 51.0 & 32.6 & 46.2 & 74.1 & 62.7 & 43.1 & 56.0\\
Qwen3-VL-8B~\cite{bai2025qwen3vl,zhang2026timelens} & arXiv 2025 & 69.2 & 53.4 & 27.5 & 48.3 & 62.1 & 51.2 & 34.4 & 46.8 & 74.2 & \secondnum{64.6} & \secondnum{49.3} & 59.4\\
InternVideo3-8B~\cite{yan2026internvideo3,zhu2026timelens2} & arXiv 2026 & 75.8 & 61.7 & 32.8 & 53.2 & 60.0 & 51.4 & 33.4 & 46.3 & 72.2 & 62.6 & 48.9 & 59.2\\
\midrule
\rowcolor{tableours}
\textbf{\method-2B} & -- & \secondnum{79.8} & \secondnum{68.0} & \secondnum{38.7} & \secondnum{58.5} & \secondnum{66.8} & \secondnum{56.4} & \secondnum{37.8} & \secondnum{51.8} & 74.2 & 62.4 & 45.8 & 59.4\\
\rowcolor{tableours}
\textbf{\method-4B} & -- & \bestnum{82.1} & \bestnum{70.4} & \bestnum{40.7} & \bestnum{60.5} & \bestnum{69.2} & \bestnum{59.4} & \bestnum{40.0} & \bestnum{53.9} & \secondnum{75.4} & 63.1 & 48.0 & \secondnum{60.9}\\
\bottomrule
}
\sbox{\resulttablebox}{\begin{tabular}{lc*{12}{c}}\resulttablecontent\end{tabular}}
\setlength{\tabcolsep}{\dimexpr\tabcolsep+(\textwidth-\wd\resulttablebox)/28\relax}
\begin{tabular}{lc*{12}{c}}\resulttablecontent\end{tabular}
\end{table*}

\subsection{Spatiotemporal grounding}
\label{sec:tube-results}

Both models use a 2-FPS grid capped at 64 frames for STVG reranking and evaluation (Table~\ref{tab:stvg_summary}). On the full HC-STVG v1 test set, \method-4B scores $72.2/53.4$ mean temporal/video IoU, $11.9/9.3$ points above STVG-o1-7B~\cite{Gu2025STVGo1}. On v2 validation, it exceeds STVG-o1-7B by $4.1$ temporal-IoU points and DEViL-7B~\cite{Gao2025DEViL} by $7.6$ video-IoU points.

On VidSTG declarative/interrogative queries, \method-4B exceeds VideoGrounding-DINO~\cite{Wasim2024VideoGroundingDINO} by $2.4/1.7$ temporal-IoU points and $2.0/1.4$ video-IoU points. Its video-IoU gains over STVG-o1-7B are $3.2/3.4$ points. Scaling from 2B to 4B adds $0.9/1.1$ video-IoU points and $0.6/0.2$ temporal-IoU points.

\begin{table*}[!tbp]
\centering
\caption{Spatiotemporal grounding (\%). We report VidSTG test results by query type, HC-STVG v1 on the full test set (1,160 queries), and HC-STVG v2 on the standard validation set (2,000 queries). Frame sampling varies by method.}
\label{tab:stvg_summary}
\scriptsize
\renewcommand{\arraystretch}{0.95}
\setlength{\aboverulesep}{1pt}
\setlength{\belowrulesep}{1pt}
\setlength{\tabcolsep}{3pt}
\def\resulttablecontent{
\toprule
\multirow{2}{*}{Method} & \multirow{2}{*}{Venue/Year} & \multicolumn{2}{c}{VidSTG (Declarative)} & \multicolumn{2}{c}{VidSTG (Interrogative)} & \multicolumn{2}{c}{HC-STVG v1 test} & \multicolumn{2}{c}{HC-STVG v2 val}\\
\cmidrule(lr){3-4}\cmidrule(lr){5-6}\cmidrule(lr){7-8}\cmidrule(lr){9-10}
 & & $m_{\mathrm{tIoU}}$ & $m_{\mathrm{vIoU}}$ & $m_{\mathrm{tIoU}}$ & $m_{\mathrm{vIoU}}$ & $m_{\mathrm{tIoU}}$ & $m_{\mathrm{vIoU}}$ & $m_{\mathrm{tIoU}}$ & $m_{\mathrm{vIoU}}$\\
\midrule
STGRN~\cite{Zhang2020STGRN} & CVPR 2020 & 48.5 & 19.8 & 47.0 & 18.3 & -- & -- & -- & --\\
STGVT~\cite{Tang2022STGVT} & TCSVT 2022 & -- & 21.6 & -- & -- & -- & 18.2 & -- & --\\
STVGBert~\cite{Su2021STVGBert} & ICCV 2021 & -- & 24.0 & -- & 22.5 & -- & 20.4 & -- & --\\
TubeDETR~\cite{Yang2022TubeDETR} & CVPR 2022 & 48.1 & 30.4 & 46.9 & 25.7 & 43.7 & 32.4 & 53.9 & 36.4\\
STCAT~\cite{Jin2022STCAT} & NeurIPS 2022 & 50.8 & 33.1 & 49.7 & 28.2 & 49.4 & 35.1 & -- & --\\
CSDVL / STVGFormer~\cite{Lin2023CSDVL} & CVPR 2023 & -- & 33.7 & -- & 28.5 & -- & 36.9 & 58.1 & 38.7\\
CG-STVG~\cite{Gu2024CGSTVG} & CVPR 2024 & 51.4 & 34.0 & 49.9 & 29.0 & 52.8 & 38.4 & 60.0 & 39.5\\
TA-STVG~\cite{Gu2025TASTVG} & ICLR 2025 & 51.7 & 34.4 & 50.2 & 29.5 & 53.0 & 39.1 & 60.4 & 40.2\\
VideoGrounding-DINO~\cite{Wasim2024VideoGroundingDINO} & CVPR 2024 & 52.0 & 34.7 & 50.8 & 29.9 & -- & 38.3 & -- & 39.9\\
E3M~\cite{Bao2024E3M} & ECCV 2024 & -- & 16.2 & -- & 10.6 & -- & 19.1 & -- & --\\
SpaceVLLM-7B~\cite{Wang2026SpaceVLLM} & AAAI 2026 & 47.7 & 27.4 & 48.5 & 25.4 & 56.9 & 39.3 & 58.0 & 34.0\\
STVG-o1-7B~\cite{Gu2025STVGo1} & arXiv 2025 & 52.1 & 33.5 & 50.5 & 27.9 & 60.3 & 44.1 & \secondnum{63.8} & 41.2\\
STVG-R1-7B~\cite{Zhang2026STVGR1} & ICLR 2026 & -- & -- & -- & -- & 56.9 & 39.1 & 61.3 & 40.8\\
DEViL-7B~\cite{Gao2025DEViL} & ACM MM 2026 & 50.2 & 33.6 & 48.5 & 28.8 & 59.0 & 43.1 & 61.7 & 42.5\\
\midrule
\rowcolor{tableours}
\textbf{\method-2B} & -- & \secondnum{53.8} & \secondnum{35.8} & \secondnum{52.3} & \secondnum{30.2} & \secondnum{68.0} & \secondnum{50.1} & 63.3 & \secondnum{48.5}\\
\rowcolor{tableours}
\textbf{\method-4B} & -- & \bestnum{54.4} & \bestnum{36.7} & \bestnum{52.5} & \bestnum{31.3} & \bestnum{72.2} & \bestnum{53.4} & \bestnum{67.9} & \bestnum{50.1}\\
\bottomrule
}
\begin{tabular*}{\textwidth}{@{\extracolsep{\fill}}lc*{8}{c}}\resulttablecontent\end{tabular*}
\end{table*}

\subsection{Ablation studies}
\label{sec:ablation}

All ablations use \method-2B. We denote mean temporal and video IoU by $m_t$ and $m_v$, respectively. The default VidSTG $m_v$ of $33.0$ is the unweighted mean of the two query-type scores in Table~\ref{tab:stvg_summary}.

\paragraph{Perception interfaces.}
Table~\ref{tab:ablation} compares two jointly trained models with the same video-first input order. The causal model predicts temporal endpoints from text or response positions for VTG and STVG and uses a SEG token for RVOS. The bidirectional model scores boundary states and uses query--boundary mask conditions. Its gains of $7.9$--$18.7$ points reflect changes to both attention and readout. With mask conditioning fixed to the query and boundaries, bidirectional attention adds $1.5/1.6$ points on MeViS/ReVOS (Table~\ref{tab:ablation_mask}a,b).

\begin{table}[!htbp]
\caption{Perception interfaces under joint training (\%). The causal model uses the linear readout in Table~\ref{tab:ablation_temporal}b for grounding and a SEG token for RVOS. Char. denotes Charades-TimeLens.}
\label{tab:ablation}
\centering\footnotesize
\renewcommand{\arraystretch}{1.0}
\setlength{\tabcolsep}{2pt}
\begin{tabular*}{\linewidth}{@{\extracolsep{\fill}}lccccc@{}}
\toprule
 & \multicolumn{2}{c}{RVOS} & VTG & \multicolumn{2}{c}{STVG}\\
\cmidrule(lr){2-3}\cmidrule(lr){4-4}\cmidrule(lr){5-6}
 & MeViS & ReVOS & Char. & VidSTG & HC-v2\\
Interface & $\jf$ & $\jf$ & $m_t$ & $m_v$ & $m_t$\\
\midrule
Causal & \secondcell{54.2} & \secondcell{58.2} & \secondcell{45.4} & \secondcell{19.2} & \secondcell{44.6}\\
\rowcolor{tableours}Bidirectional & \bestcell{62.1} & \bestcell{69.6} & \bestcell{58.5} & \bestcell{33.0} & \bestcell{63.3}\\
\bottomrule
\end{tabular*}
\end{table}

\paragraph{Effect of temporal readout.}
Under matched training budgets (Table~\ref{tab:ablation_temporal}a), separate start and end states improve $m_t$ on Charades, VidSTG, and HC-STVG v2 by $6.5/5.2/5.9$ points over a shared end state and $1.4/1.0/1.9$ points over mean-pooled patches.

Table~\ref{tab:ablation_temporal}b compares linear prediction at text or response positions with query-conditioned boundary scoring, $\ell_t^s=(w_s+W_sh^q)^\top h_t^s$ and analogously for the end. Under causal attention, changing both the prediction positions and the scoring rule raises Charades $m_t$, VidSTG $m_v$, and HC-STVG v2 $m_t$ by $9.1$, $10.3$, and $13.7$ points, respectively. With query-conditioned scoring fixed, bidirectional attention adds $4.0$, $3.5$, and $5.0$ points. The resulting scores match those of the default linear boundary head (Eq.~\ref{eq:temporal-readout}, Table~\ref{tab:ablation_temporal}d).

Initialization, training losses, and inference decoding are tested separately (Table~\ref{tab:ablation_temporal}c,d). Random output initialization yields much lower scores than lexical initialization within the matched budget. Relative to the budget-matched start/end control, removing the IoU or ordering loss lowers temporal IoU by $1.0$--$2.3$ or $1.4$--$2.1$ points. On the same checkpoint, order-constrained decoding improves temporal IoU over independent argmax by $1.3$--$1.6$ points and over expected endpoints by $1.4$--$2.3$ points.

\begin{table}[!htbp]
\caption{Temporal readout (\%). Panels (a,c) share the budget-matched start/end control. In (b), we jointly train each variant. The causal linear head predicts endpoints from text or response positions. Panel (d) uses one checkpoint with order-constrained fallback for expected endpoints.}
\label{tab:ablation_temporal}
\centering\footnotesize
\renewcommand{\arraystretch}{1.0}
\setlength{\tabcolsep}{2pt}
\textit{(a) Boundary states}\par\vspace{2pt}
\begin{tabular*}{\linewidth}{@{\extracolsep{\fill}}lcccccc@{}}
\toprule
 & \multicolumn{2}{c}{Charades} & \multicolumn{2}{c}{VidSTG} & \multicolumn{2}{c}{HC-v2}\\
\cmidrule(lr){2-3}\cmidrule(lr){4-5}\cmidrule(lr){6-7}
Variant & $m_t$ & $R_{.7}$ & $m_t$ & $m_v$ & $m_t$ & $m_v$\\
\midrule
\rowcolor{tableours}Start/end (control) & \bestcell{58.3} & \bestcell{38.4} & \bestcell{52.8} & \bestcell{32.7} & \bestcell{63.1} & \bestcell{48.1}\\
Patch mean & 56.9 & 32.9 & 51.8 & 32.2 & 61.2 & 46.9\\
Shared end state & 51.8 & 22.0 & 47.6 & 29.7 & 57.2 & 43.8\\
\bottomrule
\end{tabular*}
\par\vspace{4pt}
\textit{(b) Readout positions and scoring}\par\vspace{2pt}
\begin{tabular*}{\linewidth}{@{\extracolsep{\fill}}lllccc@{}}
\toprule
 & & & Char. & VidSTG & HC-v2\\
Encoder & Position & Head & $m_t$ & $m_v$ & $m_t$\\
\midrule
Causal & Text/response & Linear & 45.4 & 19.2 & 44.6\\
Causal & Boundary & Query-cond. & 54.5 & 29.5 & 58.3\\
\rowcolor{tableours}Bidirectional & Boundary & Query-cond. & \bestcell{58.5} & \bestcell{33.0} & \bestcell{63.3}\\
\bottomrule
\end{tabular*}
\par\vspace{4pt}
\begin{tabular*}{\linewidth}{@{\extracolsep{\fill}}lcccccc@{}}
\toprule
 & \multicolumn{2}{c}{Charades} & \multicolumn{2}{c}{VidSTG} & \multicolumn{2}{c}{HC-v2}\\
\cmidrule(lr){2-3}\cmidrule(lr){4-5}\cmidrule(lr){6-7}
Variant & $m_t$ & $R_{.7}$ & $m_t$ & $m_v$ & $m_t$ & $m_v$\\
\midrule
\multicolumn{7}{l}{\textit{(c) Initialization and losses (matched training)}}\\
Random output init. & 9.2 & 0.6 & 8.0 & 1.5 & 9.5 & 3.0\\
No IoU loss & 57.2 & 36.1 & 51.8 & 31.8 & 60.8 & 46.6\\
No ordering loss & 56.6 & 33.0 & 51.4 & 32.0 & 61.0 & 46.7\\
\midrule
\multicolumn{7}{l}{\textit{(d) Endpoint decoding (inference only)}}\\
\rowcolor{tableours}Order-constrained decoding & \bestcell{58.5} & \bestcell{38.7} & \bestcell{53.0} & \bestcell{33.0} & \bestcell{63.3} & \bestcell{48.5}\\
Independent argmax & 57.0 & 34.2 & 51.7 & 32.2 & 61.7 & 47.3\\
Expected endpoints & 56.8 & 35.0 & 51.6 & 32.1 & 61.0 & 46.7\\
\bottomrule
\end{tabular*}
\end{table}
\newcommand{\BoxAblationTable}{%
\begin{table}[!htbp]
\caption{Spatial readout (\%). $r$ is the memory radius in native units. We compute $s=100\,m_v/m_t$ from the displayed means. The bidirectional model with local memory ($r=1$) and the query term in (a) serves as the reference for (b)--(d).}
\label{tab:ablation_readout}
\centering\footnotesize
\renewcommand{\arraystretch}{1.0}
\setlength{\tabcolsep}{2pt}
\begin{tabular*}{\linewidth}{@{\extracolsep{\fill}}lcccccc@{}}
\toprule
 & \multicolumn{3}{c}{VidSTG} & \multicolumn{3}{c}{HC-v2}\\
\cmidrule(lr){2-4}\cmidrule(lr){5-7}
Variant & $m_t$ & $m_v$ & $s$ & $m_t$ & $m_v$ & $s$\\
\midrule
\multicolumn{7}{l}{\textit{(a) Spatial memory (joint training)}}\\
Nearest unit ($r=0$) & 52.6 & 27.7 & 52.7 & 62.4 & 45.0 & 72.1\\
\rowcolor{tableours}Local memory ($r=1$) & \bestcell{53.0} & \bestcell{33.0} & \bestcell{62.3} & \bestcell{63.3} & \bestcell{48.5} & \bestcell{76.6}\\
\midrule
\multicolumn{7}{l}{\textit{(b) Memory and position (joint training)}}\\
Radius $r=2$ & 52.9 & 32.4 & 61.2 & 63.2 & 47.9 & 75.8\\
All-unit memory & 52.7 & 31.2 & 59.2 & 63.0 & 46.5 & 73.8\\
No relative time & 52.6 & 30.6 & 58.2 & 62.9 & 46.0 & 73.1\\
No spatial encoding & 52.3 & 29.3 & 56.0 & 62.5 & 43.7 & 69.9\\
\midrule
\multicolumn{7}{l}{\textit{(c) Encoder and frame-query term ($r=1$)}}\\
Bidir., no query term & 52.0 & 27.8 & 53.5 & 62.1 & 41.7 & 67.1\\
Causal, query term & 52.4 & 30.3 & 57.8 & 62.6 & 45.6 & 72.8\\
Causal, no query term & 51.7 & 26.8 & 51.8 & 61.6 & 40.1 & 65.1\\
\midrule
\multicolumn{7}{l}{\textit{(d) Tube reranking (inference only)}}\\
No tube reranking & 52.4 & 32.6 & 62.2 & 62.8 & 48.1 & 76.6\\
\bottomrule
\end{tabular*}
\end{table}
}

\newcommand{\MaskAblationTable}{%
\begin{table}[!htbp]
\caption{Mask conditions (\%). Panel (a) varies the signal and its temporal granularity. Panel (b) varies attention at fixed conditions. All variants use three conditioning rows per unit. GroundMoRe reports $\jf$ by question type.}
\label{tab:ablation_mask}
\centering\footnotesize
\renewcommand{\arraystretch}{1.0}
\setlength{\tabcolsep}{2pt}
\begin{tabular*}{\linewidth}{@{\extracolsep{\fill}}lcccc@{}}
\toprule
 & MeViS & ReVOS & \multicolumn{2}{c}{GroundMoRe}\\
\cmidrule(lr){4-5}
Variant & $\jf$ & $\jf$ & Seq. & Causal\\
\midrule
\multicolumn{5}{l}{\textit{(a) Conditioning signals}}\\
\rowcolor{tableours}Query + boundaries & \bestcell{62.1} & \bestcell{69.6} & \bestcell{62.8} & \bestcell{56.4}\\
Query only & 58.9 & 66.5 & 59.7 & 53.6\\
Boundary states only & 47.2 & 55.4 & 49.8 & 44.1\\
Query + pooled patches & 60.2 & 67.6 & 60.7 & 54.6\\
Average over time & 60.4 & 67.8 & 60.9 & 54.6\\
\midrule
\multicolumn{5}{l}{\textit{(b) Encoder controls at fixed conditions}}\\
Causal, query + boundaries & 60.6 & 68.0 & 61.2 & 54.9\\
Causal, boundaries only & 45.8 & 53.9 & 48.3 & 42.8\\
\bottomrule
\end{tabular*}
\end{table}
}
\BoxAblationTable

\paragraph{Effect of spatial readout.}
Under joint training (Table~\ref{tab:ablation_readout}a,b), a memory radius of one gives the highest $m_v$ on VidSTG and HC-STVG v2. It improves on the nearest unit alone by $5.3/3.5$ points and on all-unit memory by $1.8/2.0$ points. Without the frame-query term $W_qh^q$ in Eq.~\ref{eq:frame-query}, $m_v$ is $5.2/6.8$ points lower with bidirectional attention and $3.5/5.5$ points lower with causal attention (Table~\ref{tab:ablation_readout}c). On the same checkpoint, tube reranking raises $m_t$ by $0.6/0.5$ points and $m_v$ by $0.4$ points on both datasets (Table~\ref{tab:ablation_readout}d).

\paragraph{Effect of mask conditions.}
With three conditioning rows per unit (Table~\ref{tab:ablation_mask}a), combining the query with unit-specific boundaries raises $\jf$ by $2.8$--$3.2$ points over the query alone and $1.7$--$1.9$ points over temporal averaging after projection. Boundary states alone give the lowest scores.

\begin{figure*}[!tbp]
  \centering
  \includegraphics[width=\textwidth]{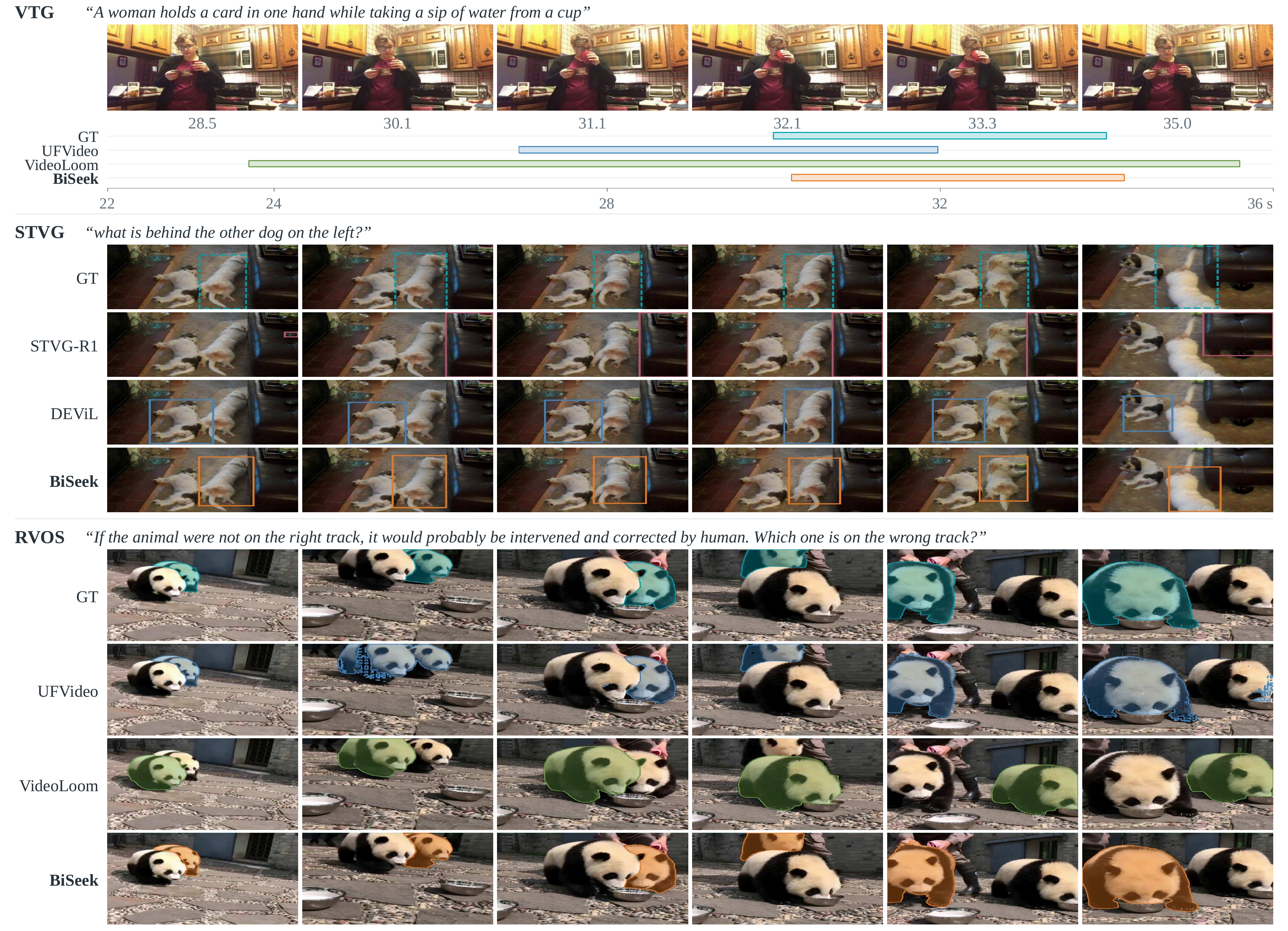}
  \caption{\textbf{Qualitative comparisons with representative methods.}
  \method-4B on Charades-TimeLens (VTG), VidSTG (STVG), and ReasonVOS (RVOS).
  Each example shows six frames from left to right. STVG and RVOS use the same frames for every method, with one method per row.
  VTG intervals show clip-relative seconds before rounding. Cyan denotes ground truth and orange denotes \method predictions.}
  \label{fig:qualitative_comparison}
\end{figure*}
\begin{figure}[!tb]
  \captionsetup{font=footnotesize}
  \centering
  \includegraphics[width=.85\linewidth]{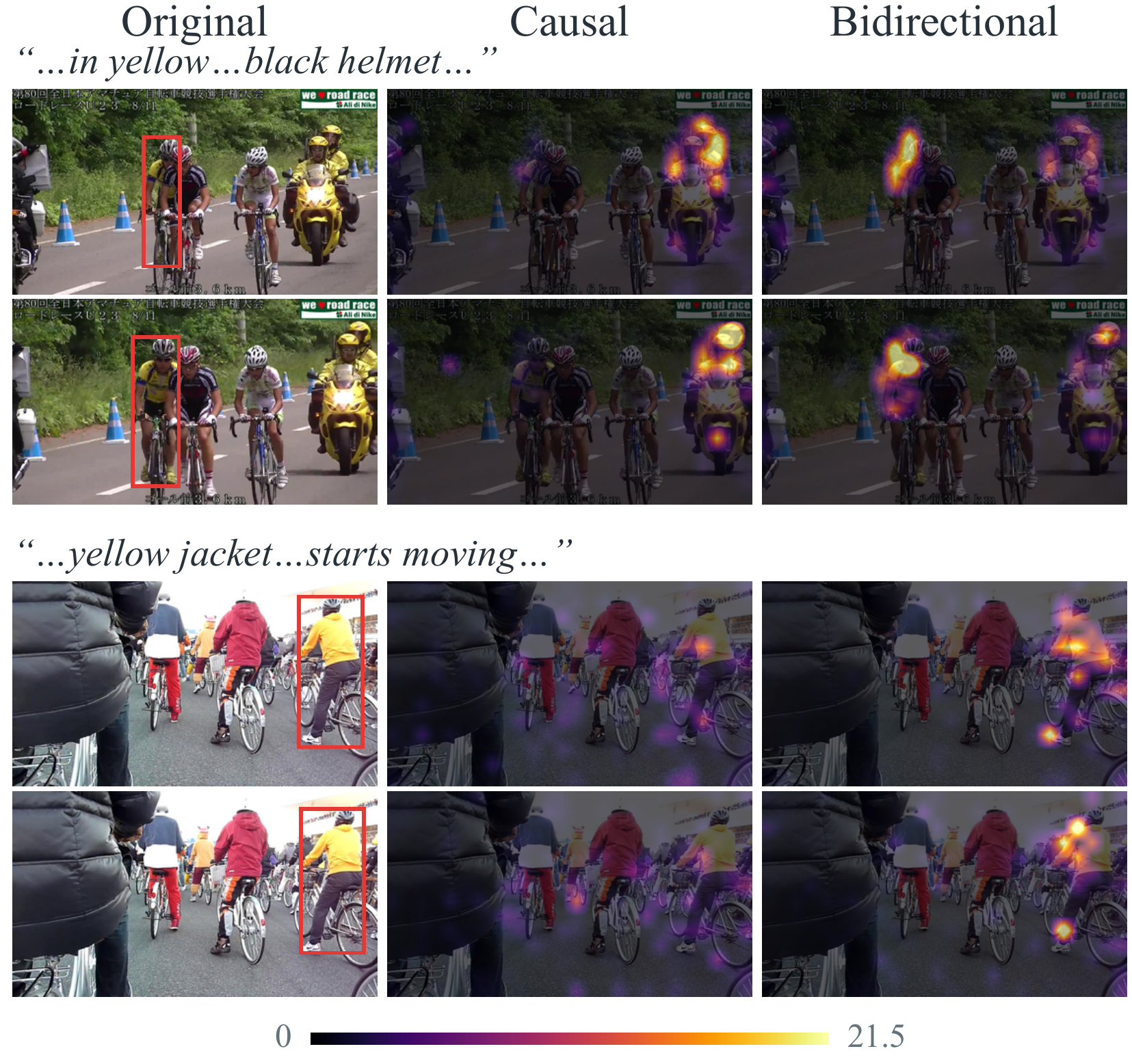}
  \caption{\textbf{Query attention.}
  Causal/query-only and bidirectional/query--boundary \method-2B variants on
  the same frames. The checkpoints also differ in training history. Red boxes mark the target in the original frames.
  Maps average all 16 heads at layer 14 and are divided by each unit's spatial
  mean (uniform $=1$). Two temporal units are shown per query, with one shared
  color scale across models and cases.}
  \label{fig:query_attention}
\end{figure}
\MaskAblationTable

\paragraph{Effect of joint task training.}
With the number of RVOS updates fixed (Table~\ref{tab:ablation_data}), adding VTG raises MeViS/ReVOS $\jf$ by $1.3/0.3$ points. Adding STVG gives a further $0.8/0.5$ points, for a total gain of $2.1/0.8$ points over RVOS alone.

\begin{table}[!htbp]
\caption{Effect of adding task data on RVOS (\method-2B; \%). Runs match the number of RVOS updates.}
\label{tab:ablation_data}
\centering\footnotesize
\renewcommand{\arraystretch}{1.0}
\setlength{\tabcolsep}{2pt}
\begin{tabular*}{\linewidth}{@{\extracolsep{\fill}}lcc@{}}
\toprule

Training data & MeViS & ReVOS\\
 & $\jf$ & $\jf$\\
\midrule
RVOS & 60.0 & 68.8\\
RVOS + VTG & \secondcell{61.3} & \secondcell{69.1}\\
\midrule
\rowcolor{tableours}RVOS + VTG + STVG & \bestcell{62.1} & \bestcell{69.6}\\

\bottomrule
\end{tabular*}
\end{table}

\subsection{Qualitative results}
\label{sec:qualitative}

In the VTG example of Figure~\ref{fig:qualitative_comparison}, \method predicts $30.2$--$34.2$~s for holding a card while drinking, close to the annotated $30$--$34$~s interval. UFVideo~\cite{pan2025ufvideo} shifts the prediction earlier to $26.9$--$32.0$~s, missing the event ending, while VideoLoom~\cite{shi2026videoloom} includes surrounding activity with a $23.7$--$35.6$~s interval.

For STVG, \method follows the dog specified by its relationship to the other dog as their poses and relative positions change. STVG-R1 places boxes on background regions, and DEViL often selects the other dog or only part of the target. For RVOS, ``corrected by human'' identifies the panda involved in the interaction. \method follows this panda with more complete masks. VideoLoom selects the foreground animal, while UFVideo's target masks exhibit missing regions and fragmented boundaries.

Figure~\ref{fig:query_attention} compares attention maps from the causal/query-only and bidirectional/query--boundary variants. In the black-helmet cyclist case, the causal map peaks on the yellow motorcyclist, whereas the bidirectional map concentrates on the marked cyclist across both temporal units. The two \mbox{riders} share yellow clothing, making the helmet an important distinguishing cue. In the yellow-jacket case, both variants respond to the target rider, with stronger target-aligned spatial peaks in the bidirectional maps.

\section{Conclusion}

We presented \method, a bidirectional video--query encoder for fine-grained perception. Joint video--query contextualization associates instruction semantics with native temporal and spatial positions. Structure-preserving readouts use these positions to predict intervals, box tubes, and mask sets from one backbone encoding. Both 2B and 4B variants support all three tasks. The 4B model achieves strong results on Charades-TimeLens and leads the listed comparisons on ReVOS and GroundMoRe. Controlled comparisons show complementary benefits from bidirectional encoding and task-specific readouts. Native unit boundaries improve event localization, while local patch memories preserve the spatial evidence used for box prediction. Query--boundary conditions combine referring semantics with temporally indexed evidence for mask prediction. At a fixed number of RVOS updates, joint training improves segmentation on MeViS and ReVOS. Native video states thus provide a common interface for language-guided video~perception.

\section*{LLM Usage Statement}
During the preparation of this manuscript, the authors used ChatGPT to assist with organizing research materials, conducting literature reviews, supporting code development, and improving the clarity, grammar, and overall presentation of the manuscript. Additionally, GPT-Image was used to provide suggestions for preliminary method illustrations and conceptual figure drafts. All AI-generated content was carefully reviewed, verified, and, where necessary, revised by the authors. The authors take full responsibility for the accuracy, integrity, and originality of the manuscript.

{\fontsize{8.15}{9.3}\selectfont
\setlength{\bibsep}{0pt}

}

\end{document}